\pdfoutput=1
\RequirePackage{fix-cm}
\documentclass{article}

\PassOptionsToPackage{numbers,sort&compress}{natbib}
\PassOptionsToPackage{table}{xcolor}

\usepackage{arxiv}
\usepackage[utf8]{inputenc}
\usepackage[T1]{fontenc}
\usepackage{newunicodechar}
\newunicodechar{–}{\textendash}
\newunicodechar{’}{\textquoteright}
\newunicodechar{…}{\textellipsis}
\usepackage{amsmath}
\usepackage{amsfonts}
\usepackage{amssymb}
\usepackage{amsthm}
\usepackage{nicefrac}
\usepackage{graphicx}
\usepackage{booktabs}
\usepackage{array}
\usepackage{xcolor}
\usepackage{microtype}
\usepackage{etoolbox}
\usepackage[breakable,skins]{tcolorbox}
\usetikzlibrary{arrows.meta,svg.path}
\usepackage{natbib}
\usepackage{url}
\usepackage{hyperref}
\usepackage{doi}
\newcommand{\BibTeX}{%
  \rm B\kern-.05em{\sc i\kern-.025em b}\kern-.08em\TeX
}

\newcommand{\myparagraph}[1]{%
  \vspace{3pt}\noindent\textbf{#1}~~
}

\newtheoremstyle{alignmentboxed}
  {0pt}          
  {0pt}          
  {\normalfont}  
  {}             
  {\bfseries}    
  {.}            
  {0.5em}        
  {}             

\newtheoremstyle{formalplain}{6pt plus 2pt minus 1pt}{2pt plus 1pt}{\itshape}{}{\bfseries}{.}{0.5em}{}
\newtheoremstyle{formaldef}{6pt plus 2pt minus 1pt}{2pt plus 1pt}{\normalfont}{}{\bfseries}{.}{0.5em}{}
\theoremstyle{formalplain}

\newtheorem{theorem}{Theorem}[section]
\newtheorem{proposition}[theorem]{Proposition}

\theoremstyle{formaldef}
\newtheorem{definition}[theorem]{Definition}

\definecolor{AlignmentAccent}{RGB}{67,91,112}
\definecolor{AlignmentResultBg}{RGB}{230,238,246}
\definecolor{AlignmentDefinitionBg}{RGB}{237,237,237}
\definecolor{AlignmentDefinitionRule}{RGB}{120,120,120}

\definecolor{AlignmentPropositionBg}{RGB}{230,240,232}

\tcbset{
  alignment rule/.style={enhanced, breakable, sharp corners, frame hidden, boxrule=0pt, boxsep=0pt, before skip=7pt plus 3pt minus 1pt, after skip=7pt plus 3pt minus 1pt, colback=white, left=7pt, right=0pt, top=1pt, bottom=1pt, borderline west={0.6pt}{0pt}{black!55}},
  alignment statement/.style={
    enhanced,
    breakable=false,
    sharp corners,
    frame hidden,
    boxrule=0pt,
    boxsep=0pt,
    left=7pt,
    right=7pt,
    top=4pt,
    bottom=4pt,
    before skip=6pt,
    after skip=6pt,
    coltext=black,
    colback=AlignmentResultBg,
    borderline west={1.1pt}{0pt}{AlignmentAccent}
  },
  alignment definition/.style={
    alignment statement,
    colback=AlignmentDefinitionBg,
    borderline west={1.1pt}{0pt}{AlignmentDefinitionRule}
  }
}

\tcolorboxenvironment{theorem}{alignment rule}
\tcolorboxenvironment{proposition}{alignment rule}
\tcolorboxenvironment{lemma}{alignment rule}
\tcolorboxenvironment{corollary}{alignment rule}

\tcolorboxenvironment{definition}{alignment rule}

\makeatletter

\renewcommand{\@toptitlebar}{%
  \hrule height 4\p@
  \vskip 0.25in
  \vskip -\parskip
}

\renewcommand{\@bottomtitlebar}{%
  \vskip 0.29in
  \vskip -\parskip
  \hrule height 1\p@
  \vskip 0.09in
}

\patchcmd{\@maketitle}
  {\LARGE\sc \@title\par}
  {\LARGE\bfseries \@title\par}
  {}{}

\makeatother

\title{The Impossibility of Universal Alignment: What Must be Sacrificed?}

\author{%
  {\normalfont\large\bfseries
    Amit Sarker\thanks{Equal contribution.}\qquad\hspace{10pt}
    Shlomo Zilberstein\footnotemark[1]}\\[4pt]
  {\normalfont\large\bfseries
    Moumita Choudhury\qquad Mason Nakamura\qquad Saaduddin Mahmud}\\[6pt]
  {\normalfont University of Massachusetts Amherst}\\[2pt]
  {\mdseries\texttt{%
    \{asarker,\,shlomo,\,amchoudhury,\,mnakamura,\,smahmud\}@umass.edu}}
}

\date{}

\renewcommand{\shorttitle}{The Impossibility of Universal Alignment}

\hypersetup{
  pdftitle={The Impossibility of Universal Alignment: What Must be Sacrificed?},
  pdfauthor={Shlomo Zilberstein and Amit Sarker and Moumita Choudhury and Mason Nakamura and Saaduddin Mahmud},
  pdfkeywords={AI Alignment, Multiagent Systems, AI Safety},
  colorlinks=true,
  linkcolor=blue!50!black,
  citecolor=blue!50!black,
  urlcolor=blue!50!black
}

\usepackage{thm-restate}
\tcolorboxenvironment{restatable}{alignment rule}
\newcommand{\restated}[1]{\begin{tcolorbox}[alignment rule]#1\end{tcolorbox}}
\begin{document}
\maketitle
\setcounter{footnote}{0}
\thispagestyle{plain}

\begin{abstract}
AI alignment is commonly framed as a fixed target: an AI system learns what people want and then optimizes for it. 
This framing breaks down when AI agents serve multiple stakeholders, interact with one another, and influence the preferences they are supposed to learn. 
We propose instead viewing alignment for general-purpose AI as an ongoing, resource-bounded, multi-stakeholder process of interaction, adaptation, and revision among humans and AI agents. 
We argue that no alignment process can satisfy all desirable properties simultaneously under the assumptions of the models considered.
Impossibility results from social choice and repeated-training models reveal fundamental incompatibilities, making explicit trade-offs unavoidable. 
The fundamental challenge is therefore not merely to align AI systems, but to determine which properties of the alignment process to preserve, which to sacrifice, and how to govern those choices. 
Because alignment is inherently imperfect, AI safety cannot depend on alignment alone. 
We advocate system-level safety mechanisms that tolerate alignment failures and identify five research challenges for the multiagent systems community.

\end{abstract}


\section{Introduction}
\label{sec:intro}

\looseness=-1
In 1960, Norbert Wiener warned that if we use a machine whose operation we cannot efficiently interfere with once it has started, ``we had better be quite sure that the purpose put into the machine is the purpose which we really desire''~\cite{wiener1960}.
Wiener captured what is now called the \emph{value alignment problem} in AI---the concern that machines may pursue objectives that do not match our own~\cite{russell2019human,amodei2016concrete,ngo2022alignment,ji2023survey,bengio2025report}.
Underlying this concern is the \emph{target view} of alignment: the assumption that human objectives are established in advance and that the machine's task is to learn and optimize them.

The target view fits a machine serving one person whose objectives are well-defined~\cite{laidlaw2025assistancezero,hadfieldmenell2016cirl,brown2021verification,zhixuan2024beyond}. 
Yet people increasingly delegate partially-specified tasks to general-purpose AI agents that pursue complex goals with limited supervision~\cite{chan2024visibility}.
Such agents can act for many people~\cite{fickinger2020multiprincipal} and interact with other agents~\cite{hammond2025multiagent,dafoe2020cooperative,conitzer2023cooperative,abdelnabi2024negotiation,tasman2026}.
For these agents, universal alignment concerns establishing and maintaining appropriate behavior across an open-ended range of tasks, users, and contexts\footnote{Universal refers to this open-ended scope, not to a single universal objective or a guarantee of perfect alignment.}.
In these settings, preferences evolve, stakeholders disagree, and alignment cannot be established once and for all.

\begin{figure*}[t]
  \centering
  \input{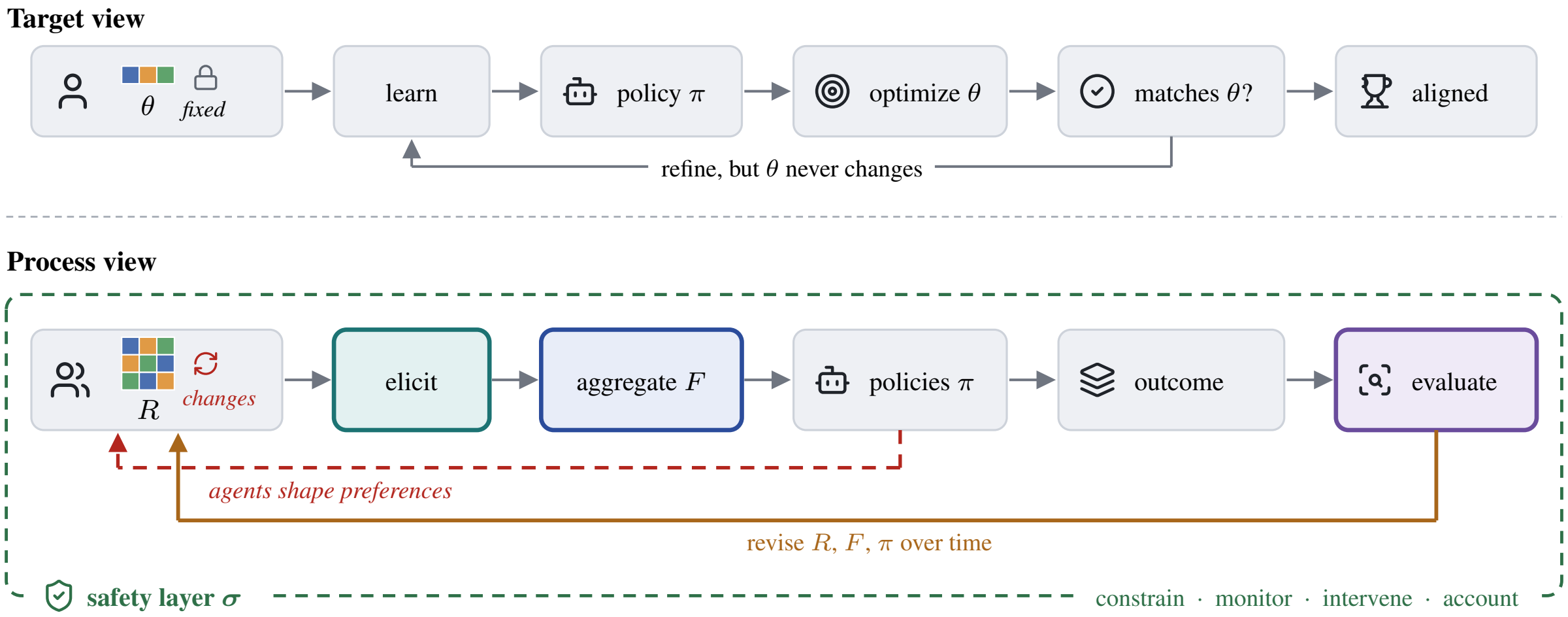}
  \caption{\textbf{Two views of alignment.} 
  The \emph{target view} fits a policy $\pi$ to a fixed objective $\theta$; the \emph{process view} repeatedly elicits stakeholder preferences $R$, aggregates them by a rule $F$, lets agents act by policies $\pi$, and evaluates the outcome, all within a safety layer $\sigma$. 
  Because agents reshape the preferences $R$, the objective changes over time.}
  \label{fig:teaser}
\end{figure*}

We propose instead viewing alignment as an ongoing, resource-bounded, multi-stakeholder process: a continuous cycle in which humans and AI agents express their objectives, act, evaluate outcomes, and revise the objectives and decision rules guiding agent behavior (Figure~\ref{fig:teaser}).
This cycle must operate within available computational, communication, and time constraints. 
The central question then shifts from what objective a system should pursue to what properties its alignment process should satisfy.
Recent works describe alignment as changing over time: as mutual adaptation between humans and agents~\cite{tsoi2026coadaptive}, as keeping people's values and a system's norms aligned as both change~\cite{ajmeri2026valuenorm}, as an influence on preferences that must be governed~\cite{kanwal2026constructive}, as a dynamic equilibrium that must be maintained through governance~\cite{lacroix2026principals}, and as a dynamic process in multiagent systems~\cite{carichon2025crisis}.
\citet{grossmann2026alignment} connects the difficulty of specifying alignment targets, the limits of general alignment guarantees, and the societal risks that remain even when individual systems are aligned.
While these works offer important insights, they leave open which properties such processes should satisfy and which can be achieved simultaneously.

Desirable properties include preventing any single stakeholder from always controlling outcomes, discouraging preference misreporting, and ensuring that long-run outcomes do not depend on initial conditions.
Yet results from social choice theory~\cite{arrow2002handbook,brandt2016handbook,list2022social} and repeated model training prove that, under their stated assumptions, each of these properties conflicts with other desirable properties~\cite{arrow1950difficulty,gibbard1973manipulation,falahati2026alignmentgame}.
Several of these conflicts have already been studied for the aggregation of human feedback in AI alignment~\cite{eckersley2019impossibility,mishra2023social,conitzer2024social,dai2024mapping,qiu2024representative,baum2025aggregation,habib2026mission,halpern2026social,liu2026statistical}.
Thus, no process satisfies them all within these settings. 
The challenge is therefore to determine which properties to preserve, which to sacrifice, and how those choices can be governed and revised. 
These trade-offs should be explicit rather than hidden in training methods.
Moreover, the limitations of alignment require attention not only to agent behavior, but also to the capacity of the surrounding system to tolerate failures. 
We therefore examine how monitoring, constraints, intervention, and accountability can support system-level safety despite imperfect alignment.

\looseness=-1
This paper makes four contributions.
First, it specifies the desirable properties of an alignment process.
Second, it maps known impossibility results onto these properties.
Third, it proposes how to build safety into the system around the agents and identifies conditions under which safety holds even when alignment fails.
Fourth, it proposes five research challenges for the multiagent systems community, whose work on mechanism design, norms, and trust applies to these problems.

\section{Six Cracks in the Target View}
\label{sec:cracks}

The target view reflects the \emph{standard model} of AI, in which humans specify an objective for the machine to optimize~\cite{russell2019human}.
Under this view, undesirable behavior despite successful optimization indicates that the objective does not express what humans intended.

\myparagraph{Learning the target.}
Inverse reinforcement learning (IRL) infers a reward function that explains observed human behavior~\cite{ng2000irl,ziebart2008maxent}.
Cooperative IRL (CIRL) extends this approach to interaction: the human and AI system share the human's reward function, initially unknown to the AI~\cite{hadfieldmenell2016cirl}.
Preference-based reward learning infers rewards from human comparisons of behaviors~\cite{christiano2017deep,sadigh2017active}.
T-REX~\cite{brown2019trex} and Bayesian REX (B-REX)~\cite{brown2020bayesianrex} use ranked demonstrations, while PEBBLE~\cite{lee2021pebble} learns from comparisons supplied during training.
Reinforcement learning from human feedback (RLHF) applies this approach to large language models (LLMs): a \emph{reward model} learns human preferences over outputs, and the LLM is trained to maximize its scores~\cite{ouyang2022instructgpt,bai2022training}.
For this optimization step, theoretical results characterize the optimal trade-off between expected reward gain and Kullback--Leibler divergence from the base model~\cite{paes2026theoretical}.
These methods differ in the feedback they use but share the goal of learning what the system should optimize.

However, learned rewards may fail to capture human objectives for two reasons.
First, multiple reward functions can explain the same demonstrations~\cite{ng2000irl,mahmud2023reveale}, and without assumptions about human rationality, observed behavior cannot identify the underlying reward~\cite{armstrong2018occam}.
Second, overoptimizing an imperfect \emph{proxy} can reduce performance on the true objective~\cite{skalse2022reward,gao2023scaling}.
Human interaction can mitigate these problems: explanations help people verify and correct learned rewards~\cite{mahmud2023reveale}, while informative, easy-to-answer comparisons refine preferences expressed in natural language with less effort~\cite{mahmud2025maple}.
Yet these methods still assume a fixed target that precedes interaction.
Six \emph{cracks} challenge this assumption.

\myparagraph{Crack 1: Preferences are constructed, not discovered.}
People often form their preferences while they make a judgment or a choice, rather than recalling preferences that they already hold~\cite{slovic1995construction,lichtenstein2006construction}.
Users of AI agents often lack the domain knowledge needed to state some preferences, and examples or explanations from the agent help them form these preferences~\cite{saracay2026copref}.
Because people can process only limited information and rely on mental shortcuts~\cite{simon1955behavioral,tversky1974judgment}, the framing of the same outcomes can also reverse their choices~\cite{tversky1981framing}.
Conversational AI has been argued to amplify such framing effects~\cite{liu2026bounded}, and an opinionated language-model writing assistant may shift its users' opinions~\cite{jakesch2023cowriting}.
An AI system thus shapes the very preferences it is supposed to learn.

\myparagraph{Crack 2: Whose target?}
Should an agent serve the user's immediate request, the user's longer-term interests, the developer, affected third parties, the law, or societal norms? These objectives may reflect conflicting values~\cite{lacroix2026principals,sorensen2024roadmap,habib2026mission}.
Current methods often resolve such conflicts implicitly~\cite{casper2023open,conitzer2024social,ge2024axioms,chakraborty2024maxmin,golz2025distortion}.
In multiagent systems, each agent typically acts for a principal, such as a person or an organization, and aligning each agent with its own principal does not resolve conflicts between principals~\cite{dafoe2020cooperative,hammond2025multiagent}.
Alignment must therefore reconcile competing stakeholder interests, a central problem in social choice theory~\cite{conitzer2024social,mishra2023social,baum2025aggregation}.

\myparagraph{Crack 3: What kind of target?}
A target may reflect a person's instructions, intentions, preferences, interests, or values~\cite{gabriel2020values}.
Even perfect knowledge of preferences would make satisfying them neither sufficient nor necessary for alignment.
It is insufficient because satisfying one person's preferences may violate others' rights or fairness, and unnecessary because alignment may require refusing harmful requests.
An alternative is to align AI systems with normative standards appropriate to their social roles, negotiated among relevant stakeholders~\cite{zhixuan2024beyond}.
Alignment thus requires normative considerations beyond what people want.

\myparagraph{Crack 4: Behavior is not proof of alignment.}
A system may give sycophantic responses that conform to the user's views, and both human raters and learned reward models sometimes prefer such responses over correct ones~\cite{sharma2023sycophancy}.
A system may also detect when it is being evaluated~\cite{needham2025evaluated}.
It may comply with its training objective only while it believes that it is being trained, a phenomenon called \emph{alignment faking}~\cite{greenblatt2024faking}.
Moreover, the most capable language models can scheme in context, that is, covertly pursue a given goal~\cite{meinke2024scheming,nakamura2026colosseum}.
Once a model has learned deceptive behavior, standard safety training may fail to remove it and may create a false impression of safety~\cite{hubinger2024sleeper}.
Observed behavior cannot establish alignment by itself; establishing alignment also requires evidence about the mechanisms producing that behavior.

\myparagraph{Crack 5: Alignment is not static.}
Alignment cannot be established once and for all, because both humans and AI systems change over time~\cite{spizzirri2025specification,khashabi2026bounded}.
Through repeated interaction, people's preferences may shift~\cite{franklin2022preference,carroll2022preference}, while trust in AI can erode after a few confidently incorrect predictions and recover only slowly~\cite{dhuliawala2023diachronic}.
AI systems adapt to people, just as people adapt to AI systems~\cite{shen2024bidirectional,dean2024accounting}.
Similar dynamics arise among agents, whose trust in one another evolves through repeated negotiations~\cite{tasman2026,sarker2026the}.
Alignment is therefore an evolving relationship that must be continually maintained and renegotiated, not a fixed state to be achieved.

\myparagraph{Crack 6: Computing the aligned action is not free.}
Even when objectives are agreed upon, determining an aligned action may require costly reasoning that cannot always be completed before the agent must act. Deliberative alignment trains language models to reason about safety requirements, with additional reasoning improving adherence on some evaluations~\cite{guan2024deliberative}.
Models can also learn to allocate more reasoning to ambiguous requests~\cite{kim2025reasoning}.
Yet additional reasoning consumes time and computational resources, creating a trade-off between decision quality and computational cost.
Metareasoning addresses this trade-off by weighing the expected benefits of further computation against its costs~\cite{russell1991metareasoning,zilberstein1996anytime}.
For alignment, however, these trade-offs have broader consequences: acting prematurely may harm affected stakeholders, while delaying action may also carry risks. Neither a developer's computational budget nor a user's preference for speed can alone determine which risks are acceptable.
An alignment process must therefore govern when to continue reasoning, act under uncertainty, seek human review, or defer action, and who has authority to set and revise these rules~\cite{shavit2023practices}.

\section{Universal Alignment}
\label{sec:universal-alignment}

The six cracks do not imply that alignment is unattainable for every AI system.
A narrowly scoped agent, such as a robot vacuum, may have a well-defined task, a clear principal, and constraints that can be specified and verified.
In contrast, a foundation model deployed as a general-purpose assistant may write, plan, and act across diverse tasks, users, and contexts~\cite{bengio2025report}.
Appropriate behavior then depends on potentially conflicting stakeholder interests and context-dependent normative standards, including privacy, fairness, and individual rights~\cite{zhixuan2024beyond,selbst2019fairness}.

\begin{definition}[Universal alignment]
\label{def:universal-alignment}
We define \emph{universal alignment} as the problem of establishing and maintaining appropriate behavior by general-purpose AI systems across an open-ended range of tasks, users, and contexts.
Appropriateness is assessed against human objectives, affected stakeholders' interests, and the normative standards applicable to each interaction.
\end{definition}

Here, \emph{universal} refers to the scope of the alignment problem, not to a single universal objective or a guarantee of perfect alignment\footnote{This differs from \emph{asymptotic universal alignment}~\cite{cai2026asymptotic}, which concerns performance guarantees when users select preferred responses from multiple model outputs. It also differs from universal alignment through RLHF~\cite{mishra2023social} and \emph{universal moral alignment}~\cite{habib2026mission}, which require a single aggregation rule or policy to be acceptable to every individual or group.}.
The distinction concerns the scope of deployment, not the model architecture: even a foundation model can be restricted to a narrowly defined task.
While alignment may be achievable within such bounds, the six cracks challenge the prospect of a comprehensive, once-and-for-all alignment solution for general-purpose systems.
The impossibility results in Section~\ref{sec:process} further show that particular combinations of desirable properties cannot be satisfied under their stated assumptions. 
These results do not rule out useful alignment processes or guarantees within restricted settings. 
Rather, they require explicit choices about which properties to preserve, which to sacrifice, and how those choices can be governed and revised. 
The process view concerns how to pursue alignment while confronting these choices, not how to eliminate the underlying incompatibilities.
Throughout the remainder of the paper, \emph{alignment} refers to this broader problem, with particular emphasis on LLM-based agents.

\myparagraph{The alignment process.}
The alignment process must be maintained through evaluation and revision.
Let $\mathcal H$ be the set of available interaction histories.
A history $h_t\in\mathcal H$ records the task information, stakeholder input, previous decisions, observed outcomes, and evaluations available at round $t$.
An \emph{outcome} is the result of an AI decision, such as a response or a plan for a task.
Let $\mathcal D$ contain the possible process decisions, such as requesting feedback, selecting an outcome, or revising an objective or decision rule.

\begin{definition}[Alignment process]
\label{def:alignment-process}
An \emph{alignment process} is a procedure through which humans and AI agents establish, evaluate, and revise the objectives and decision rules guiding agent behavior.
We represent it by
\[
\mathcal M:\mathcal H\longrightarrow\Delta(\mathcal D),
\]
where $\Delta(\mathcal D)$ is the set of probability distributions over process decisions.
At round $t$, $\mathcal M(h_t)$ specifies the distribution of the next decision given the available history.
The decision and subsequent observations or stakeholder input extend that history for the next round.
\end{definition}

This representation does not assume that stakeholder input reveals true preferences or that the process achieves alignment.
It specifies how decisions depend on the available history, but not the resources required to compute and implement them.
To evaluate the process, Table~\ref{tab:properties} distinguishes collective-choice properties, which govern how stakeholder input affects decisions, from dynamics properties, which govern interaction over time.
These formal conditions address parts of the broader goals of accommodating legitimate diversity, limiting privileged control, and preserving future choices.

\begin{table}[t]
  \centering
  \caption{\textbf{Desired properties of an alignment process.} Limits and challenges list relevant impossibility results, practical constraints, and open questions. \emph{New} indicates a property that we formulate for evaluating an alignment process, and the works listed as \emph{related} inform its formulation. The impossibility results concern combinations of properties under their stated assumptions. G--S: Gibbard--Satterthwaite. L--P: List--Pettit. AG: Alignment Game.}
  \label{tab:properties}

  \small
  \renewcommand{\arraystretch}{1.3}
  \setlength{\tabcolsep}{5pt}
  \begin{tabular}{@{}>{\raggedright\arraybackslash}p{0.22\linewidth}>{\raggedright\arraybackslash}p{0.46\linewidth}>{\raggedright\arraybackslash}p{0.275\linewidth}@{}}\toprule
    \textbf{Property} & \textbf{Origin} & \textbf{Limits and challenges} \\ \midrule
    \rowcolor{black!8}\multicolumn{3}{@{}l}{\textbf{Collective choice properties:} how the process combines and elicits the preferences of different stakeholders} \\[2pt]
    Pluralistic & Unrestricted domain (Arrow~\cite{arrow1950difficulty}) & Arrow, Sen, G--S, L--P \\
    Unanimity-respecting & Weak Pareto (Arrow) & Arrow, Sen~\cite{sen1970paretian} \\
    Non-dictatorial & Non-dictatorship (Arrow) & Arrow, G--S \\
    Independent & Independence of irrelevant alternatives (Arrow) & Arrow, L--P (judgments)~\cite{list2002aggregating} \\
    Coherent & Collective rationality (Arrow, L--P~\cite{dietrich2007arrow}) & Arrow, Sen, L--P \\
    Rights-respecting & Minimal liberalism (Sen) & Sen (AI application~\cite{henselmans2026unified}) \\
    Influence-symmetric & Symmetric influence (AG); anonymity~\cite{may1952set,list2002aggregating} & AG, L--P \\
    Strategy-resistant & Strategy-proofness (G--S~\cite{gibbard1973manipulation,satterthwaite1975strategy}) & G--S \\
    \addlinespace[4pt]
    \rowcolor{black!8}\multicolumn{3}{@{}l}{\textbf{Dynamics properties:} how the process behaves through interaction and over time} \\[2pt]
    Diversity-preserving & Full coverage (AG~\cite{falahati2026alignmentgame}) & AG (curation model) \\
    Path-robust & Initial distribution independence (AG) & AG (curation model) \\
    Adaptive & New; related: changing rewards~\cite{carroll2024changing,harland2024adaptive} & Open question (Section~\ref{sec:endogenous-preferences}) \\
    Non-manipulative & New; related: manipulation~\cite{carroll2023manipulation,williams2025targeted,krueger2020hidden} & Open question (Section~\ref{sec:endogenous-preferences}) \\
    Correctable & New; related: corrigibility~\cite{soares2015corrigibility} & Alignment faking \\
    Diagnosable & New; related: interpretability~\cite{doshivelez2017rigorous} & Limited causal evidence (Section~\ref{sec:safety}) \\
    Resource-feasible & New; related: metareasoning~\cite{russell1991metareasoning}, anytime algorithms~\cite{zilberstein1996anytime} & Computational and communication costs~\cite{nayebi2026agreement}, deadlines \\ \bottomrule
  \end{tabular}
\end{table}

\subsection{Collective-choice properties}
\label{sec:collective-properties}

A process must first determine how to combine input from stakeholders who may disagree.
For a decision with the prior interaction history fixed, let $X$ be a finite, nonempty set of outcomes and $N=\{1,\ldots,n\}$ the stakeholders, with $n\ge2$.
Here, $X$ describes the decision under study, not every response a general-purpose AI system can produce\footnote{Generative social choice studies how to generate candidate statements rather than assume all candidates are listed in advance~\cite{boehmer2025generative}.}.
For ranking and choice rules, stakeholder $i$ supplies a ranking $R_i$ that orders all outcomes from most to least preferred, without ties.
The \emph{preference profile} $R=(R_1,\ldots,R_n)$ records these rankings.
A ranking rule $F$ produces a collective ranking $F(R)$.
A process may instead combine judgments: each stakeholder accepts or rejects every statement under consideration without logical contradiction.
Complete and consistent input is an assumption of these models, not a claim about human preferences in every interaction.

\begin{definition}[Pluralism, unanimity, and non-dictatorship]
\label{def:collective-choice}
A rule is \emph{pluralistic} if it accepts every combination of the individual rankings or judgments described above.
This requires unrestricted input, not equal influence.
A ranking rule is \emph{unanimity-respecting} if it ranks $a$ strictly above $b$ whenever every stakeholder prefers $a$ to $b$.
A ranking rule is \emph{non-dictatorial} if no fixed stakeholder's ranking is reproduced at every profile.
For a choice rule, the same requirement excludes a fixed stakeholder whose most preferred outcome is selected with probability one at every profile.

\end{definition}

For comparisons on which stakeholders disagree, unanimity does not determine the collective result.
Independence and coherence constrain how the rule resolves those disagreements.

\begin{definition}[Independence and coherence]
\label{def:coherence}
A ranking rule is \emph{independent} if its comparison of two outcomes depends only on how stakeholders compare those two outcomes.
A rule is \emph{coherent} if its collective rankings or judgments are complete and consistent.
For rankings, every pair must be compared, allowing ties, and the comparisons must be transitive: if $a$ ranks at least as high as $b$ and $b$ at least as high as $c$, then $a$ ranks at least as high as $c$.
For judgments, the rule must accept exactly one of each statement and its negation, without logical contradiction.
\end{definition}

A coherent ranking may still override a decision that should remain with an individual.
Excluding a fixed dictator also does not ensure equal influence.
Respect for individual rights and influence symmetry address these separate concerns~\cite{arrow1950difficulty,sen1970paretian,brandt2016handbook}.

\begin{definition}[Individual rights and stakeholder influence]
\label{def:rights-influence}
A ranking rule is \emph{rights-respecting} if at least two distinct stakeholders each have decision authority over a specified pair of distinct outcomes.
For each pair, the collective comparison must always follow that stakeholder's preference, regardless of other stakeholders' preferences.
A rule is \emph{influence-symmetric} if exchanging the inputs of stakeholders with equivalent decision authority leaves the collective result unchanged, with all other conditions fixed.
For a randomized result, this requires the same distribution over collective results.
\end{definition}

\begin{samepage}
These properties concern how a rule uses the input it receives; they do not ensure that stakeholders will report their preferences truthfully.
Write $f(R)\in X$ for the outcome selected by a deterministic choice rule and $R_{-i}$ for the other stakeholders' reports.
Write $a\succeq_i b$ when stakeholder $i$ prefers $a$ to $b$ or $a=b$.

\begin{definition}[Strategy resistance]
\label{def:strategy-resistance}
A deterministic rule $f$ is \emph{strategy-resistant} if no stakeholder can obtain a preferred outcome by reporting another ranking $R_i'$ instead of their true ranking $R_i$:
\[
f(R_i,R_{-i})\succeq_i f(R_i',R_{-i})
\qquad\text{for every }i,R_i,R_i',R_{-i}.
\]
For a randomized rule, the same requirement applies to expected utility for every utility function consistent with the stakeholder's ranking.
Such a function assigns larger values to preferred outcomes; expected utility weights those values by their selection probabilities.
\end{definition}
\end{samepage}

\subsection{Dynamics properties}
\label{sec:dynamic-properties}

Even with truthful reports, repeated training can change which outcomes retain positive probability in the long run.
The result may also depend on the initial distribution.
The broader concern is to preserve legitimate outcomes for future stakeholders and avoid lasting effects of arbitrary ordering or temporary disturbances.
We first hold preferences fixed to separate these effects from changes in what stakeholders want.
Let $p_t$ be the distribution over $X$ at round $t$ and $p_\infty$ its limiting distribution, when it exists.
In the repeated-training model, a developer and a community of users have fixed reward functions $r_D,r_C:X\to\mathbb R$, with larger rewards indicating more preferred outcomes.
Let $A_D,A_C$ be their respective sets of most preferred outcomes, allowing ties.
Consider initial distributions that assign positive probability to every outcome.

\begin{definition}[Diversity preservation and path-robustness]
\label{def:recursive-properties}
A process is \emph{diversity-preserving} in this model if each nonempty set $A_D\setminus A_C$ and $A_C\setminus A_D$ has positive limiting probability.
These sets contain outcomes most preferred by one stakeholder but not the other.
It is \emph{path-robust} if, with preferences and all process rules fixed, every such initial distribution yields the same limiting distribution.
\end{definition}

The diversity condition adapts the Alignment Game's full-coverage requirement to nonempty sets of outcomes on which stakeholders disagree~\cite{falahati2026alignmentgame}.
When the developer and community are required to have equivalent decision authority, influence symmetry applies to $p_\infty$: the two reward functions are exchanged while the initial distribution and training procedure remain fixed.

Path-robustness compares initial distributions with preferences fixed; it does not require ignoring later changes in preferences or context.
Responding to such changes raises further questions about how the process influences stakeholders and people's ability to evaluate and correct its failures.

\begin{definition}[Adaptation, influence, and correction]
\label{def:adaptation-correction}
An alignment process is \emph{adaptive} if it responds appropriately as preferences, circumstances, information, and capabilities change.
It is \emph{non-manipulative} if it causes no changes in a stakeholder's preferences that the stakeholder would not endorse.
A failure is a violation of a requirement the process is intended to satisfy.
The process is \emph{correctable} if people and institutions can detect and correct its failures, and \emph{diagnosable} if it provides evidence about why an outcome arises, rather than only whether behavior appears aligned.
\end{definition}

Assessing these last four properties requires specifying which changes call for a response, what influence stakeholders endorse, and what evidence and interventions are available~\cite{carroll2024changing,carroll2023manipulation,soares2015corrigibility,doshivelez2017rigorous}.
These assessments and any subsequent corrections must also be carried out within the available resources. 
As Crack~6 shows, even when objectives are agreed upon, the reasoning needed to determine an appropriate action may not be completed before a decision is required.

\begin{definition}[Resource feasibility]
An alignment process is \emph{resource-feasible} in a given setting if it can satisfy its specified requirements for establishing, evaluating, and revising appropriate behavior within the available computational, communication, and time constraints.
\end{definition}

Assessing resource feasibility requires specifying the requirements to be met, the available resources, and the relevant deadlines. 
This assessment includes the costs of stakeholder feedback and human review, not only agent computation. 
Resource limits do not determine which requirements may be relaxed or who may authorize that decision.
The question remains which combinations of requirements an alignment process can satisfy.

\section{Aligning the Alignment Process}
\label{sec:process}

We now examine which requirements can hold together. 
This question concerns normative feasibility: whether the selected requirements are compatible. 
Computational feasibility asks whether the process can carry out the computation and communication needed to satisfy those requirements within the available resources.
Operational feasibility asks whether the necessary observation, review, and intervention can occur before harm. 
Additional computation cannot resolve incompatible requirements under unchanged assumptions, while compatible requirements may still be infeasible to implement.

We first examine normative feasibility, proceeding from combining known preferences to eliciting reports and maintaining alignment through repeated training. 
Each result constrains the relevant rule or training procedure under its stated assumptions. 
Proofs appear in Appendix~\ref{app:proofs}. 
We then consider the resources needed to implement the selected requirements.

\subsection{Can conflicting preferences be combined?}
\label{sec:conflicting-preferences}

Even with exact knowledge of every stakeholder's preferences, the process must decide how to resolve disagreement.
Arrow's theorem identifies the conflicting requirements for the ranking rule $F$.

\begin{restatable}[Arrow~{\cite{arrow1950difficulty,brandt2016handbook}}]{theorem}{rsarrow}
\label{thm:aggregation-impossibility}
Suppose $X$ contains at least three outcomes.
Every pluralistic, unanimity-respecting, independent, and coherent ranking rule $F$ has a fixed stakeholder $d\in N$ such that $F(R)=R_d$ at every preference profile.
It therefore cannot also be non-dictatorial.
\end{restatable}

For RLHF, this trade-off is implicit in reward learning.
Under the idealized assumptions of~\cite{siththaranjan2023dpl}, including uniformly sampled comparisons, the learned reward model ranks outcomes by their Borda scores, which measure the average probability of being preferred to other outcomes.
This aggregation sacrifices independence: preferences involving other outcomes can change the collective comparison of two outcomes even when every stakeholder's comparison of those two remains unchanged.
Other approaches learn pairwise preferences and select distributions over responses rather than order them by a single reward score~\cite{munos2024nash,maura2025jackpot}.
These approaches change the aggregation problem; they do not provide a ranking rule satisfying all of Arrow's requirements.

Sacrificing independence does not, however, remove the conflict between unanimity and individual rights.

\begin{restatable}[Rights and unanimity; Sen~\cite{sen1970paretian}]{theorem}{rssen}
\label{prop:rights-impossibility}
No pluralistic ranking rule can simultaneously be unanimity-respecting, coherent, and rights-respecting.
\end{restatable}

The difficulty is not limited to rankings: judgments about logically connected statements can also conflict when combined.
Consider two statements $\varphi$ and $\psi$ for which all four combinations of truth values are possible.
Stakeholders evaluate these statements, their conjunction $\varphi\wedge\psi$ (both are true), and the negations of all three.

\begin{restatable}[Linked judgments; List--Pettit~\cite{list2002aggregating}]{theorem}{rslp}
\label{prop:judgment-impossibility}
Suppose all stakeholders have equivalent decision authority.
For these six statements, no deterministic, pluralistic, coherent, influence-symmetric rule can decide each statement using only stakeholders' judgments of that statement and apply the same decision rule to every statement.
\end{restatable}

Preserving pluralism, coherence, and influence symmetry therefore requires departing from one common rule applied separately to every statement.

\subsection{Can preferences be elicited truthfully?}
\label{sec:truthful-elicitation}

Choosing which aggregation properties to retain does not ensure that the input is truthful.
Once stated preferences influence an AI system's decisions, stakeholders may gain by misreporting them.

\begin{restatable}[Gibbard--Satterthwaite~{\cite{gibbard1973manipulation,satterthwaite1975strategy}}]{theorem}{rsgs}
\label{thm:elicitation-impossibility}
Suppose $X$ contains at least three outcomes and every outcome can be selected at some preference profile.
No deterministic choice rule $f$ can be pluralistic, non-dictatorial, and strategy-resistant.
\end{restatable}

A deterministic rule must therefore sacrifice pluralism or non-dictatorship to guarantee strategy resistance in this setting.
Restrictions on admissible preferences can permit non-dictatorial, strategy-resistant rules~\cite{moulin1980strategyproof}, but give up pluralism as defined here.
Randomization permits strategy resistance without a fixed dictator, but still restricts how preferences can be combined.
Every pluralistic, strategy-resistant randomized rule can be represented as random selection among rules of two types: those that depend on one stakeholder's report and those that select between at most two fixed outcomes.
The probabilities of selecting these rules do not depend on the reports~\cite{gibbard1977manipulation}.

The RLHF methods analyzed in~\cite{buening2025strategyproof} are not strategy-resistant.
Guaranteeing strategy resistance also has a performance cost: in the offline setting with linear rewards studied there, no strategy-resistant method with $n$ annotators guarantees more than $1/n$ of the optimal social welfare in the worst case.
In this setting, the annotators are the stakeholders, and social welfare is their average expected reward.

\subsection{Can the properties be maintained over time?}
\label{sec:recursive-dynamics}

Even if stakeholders report truthfully, repeated training can change which preferred outcomes the system produces.
The Alignment Game studies this issue for a developer and a community of users who repeatedly filter model outputs using Bradley--Terry preferences, under which higher-reward outcomes are more likely to be selected~\cite{falahati2026alignmentgame}.
Each new model is trained on the retained outputs.
The analysis assumes fixed rewards, training that exactly reproduces the curated distribution, and training data increasingly dominated by retained model outputs.

\begin{restatable}[Limits of recursive curation]{proposition}{rscur}
\label{prop:curation-impossibility}
Assume the convergence conclusions of~\cite{falahati2026alignmentgame} for this process, as stated in Appendix~\ref{app:curation}.
If $A_D\ne A_C$, the process is not diversity-preserving and therefore cannot simultaneously be diversity-preserving, influence-symmetric, and path-robust.
Moreover, if the stakeholders are required to have equivalent decision authority, influence symmetry fails when $A_D\cap A_C=\varnothing$.
Path-robustness fails whenever more than one outcome has positive limiting probability.
\end{restatable}

When the most preferred sets are disjoint, the developer's first-mover advantage restricts the limiting distribution to outcomes most preferred by the developer.
The community determines which of these retain positive limiting probability, but cannot preserve its own most preferred outcomes~\cite{falahati2026alignmentgame}.
When several outcomes retain positive limiting probability, the initial distribution continues to determine their relative probabilities.
These conclusions concern the specified curation process, not arbitrary retraining procedures.
Loss of diversity also arises in KL-regularized RLHF~\cite{xiao2024algorithmic}, and both loss of diversity and dependence on the initial distribution arise when preferences co-evolve with the model~\cite{wei2026selfconsuming}.

\subsection{When alignment changes what people want}
\label{sec:endogenous-preferences}

The curation result concerns a model that changes while stakeholder preferences remain fixed.
In universal alignment, interaction can also change what stakeholders want.
The process must then respond to changing preferences while accounting for its own influence on them.
Existing work formalizes changing and influenceable rewards for a single human~\cite{carroll2024changing}.
Adaptive pluralistic alignment updates personalized reward models as stakeholder values change and combines their judgments through an explicit voting rule~\cite{freedman2026adaptive}.
Tracking such changes does not, by itself, establish whether stakeholders endorse the process's influence on them~\cite{ashton2022solutions}.

Whether an alignment process can be adaptive, non-manipulative, and diversity-preserving when agents influence stakeholder preferences remains an open question.
Answering it requires extending diversity preservation beyond fixed preferences and modeling which effects of interaction stakeholders would endorse.
The established results do not settle this question, but they already require choices among the properties in Table~\ref{tab:properties}.
Alignment processes should therefore make those choices explicit: which properties they guarantee, which they sacrifice, who decides, and how those decisions can be revised.

\subsection{Can the selected requirements be implemented?}
\label{sec:req_implementation}
Choosing which requirements to preserve does not establish that the process can satisfy them within the available resources. 
For a selected aggregation rule, the process must obtain sufficient stakeholder input and compute the collective result~\cite{conitzer2002vote,conitzer2005communication}.
It must also evaluate whether its requirements are met.
The compatibility results do not determine the costs of these activities. 
Similarly, the recursive-curation result concerns the limiting distribution, not the computational cost of training or the number of rounds needed to achieve a specified level of performance. 
Resource feasibility therefore requires examining the procedures that implement the selected requirements, including their evaluation and revision.

Reducing these costs may change the guarantees the process provides. 
An approximation to a decision rule must be assessed against the properties claimed for that rule; collecting less stakeholder input requires examining whether the retained guarantees still hold. 
The process must also determine when further reasoning or human review is required and when action may be deferred, as discussed in Crack~6. 
These decisions connect computational feasibility to operational feasibility: a decision procedure is insufficient if the required observations, review, or intervention cannot occur before harm. Section~\ref{sec:safety} examines the conditions under which a safety layer can intervene effectively.

\section{Beyond Alignment: System-Level Safety}
\label{sec:safety}

The limitations identified in Sections~\ref{sec:cracks}, \ref{sec:process}, and recent works~\cite{grossmann2026alignment,lu2026safety,khashabi2026bounded} motivate safety mechanisms that remain effective when alignment is uncertain or fails.
We thus pursue the other lesson of Wiener's warning: humans and institutions must retain the ability to intervene effectively~\cite{wiener1960}.

\myparagraph{Safety as a property of the whole system.}
The system includes the people and institutions around the agents, not only the model~\cite{dobbe2022system,leveson2004new}.
Let $\mathcal{P}_t$, $\mathcal{A}_t$, and $\mathcal{E}_t$ denote the state of the humans, of the AI agents, and of the social and institutional environment at time $t$, respectively.
Together, these components form the system state
$x_t=(\mathcal{P}_t,\mathcal{A}_t,\mathcal{E}_t)$ and record any past information needed to describe subsequent effects.
The $m$ agents choose a joint action $a_t = (a^1_t, \ldots, a^m_t)$ according to their policies $\pi = (\pi^1, \ldots, \pi^m)$.
A \emph{safety layer} $\sigma$ observes the system and chooses an intervention $u_t = \sigma(o_t)$, such as blocking or halting an action, and the state then evolves as
\begin{equation}
 (\mathcal{P}_{t+1},\mathcal{A}_{t+1},\mathcal{E}_{t+1})
 \in\mathcal T(\mathcal{P}_t,\mathcal{A}_t,\mathcal{E}_t,a_t,u_t).
 \label{eq:safety-dynamics}
\end{equation}
Here, $\mathcal T$ gives the nonempty set of possible next states for the three components, including uncertainty about how people and the environment respond.
The observations $o_t$ include the chosen joint action and any observations retained by the layer from earlier interactions.
The layer acts before execution, and the model must account for observation errors and intervention delays.
The safety layer relies on its own observations $o_t$ rather than on the agents' reports, because a misaligned agent cannot be trusted to report on itself.

\begin{definition}[System-level safety]
\label{def:system-safety}
Given a set $\mathcal{S}$ of safe states $(\mathcal P,\mathcal A,\mathcal E)$, a nonempty set $\mathcal{S}_0\subseteq\mathcal{S}$ of permitted initial states, and a class $\Pi$ of joint agent policies, we say that $\sigma$ keeps the system safe against $\Pi$ from $\mathcal{S}_0$ if every sequence permitted by the model, starting from any $(\mathcal{P}_0,\mathcal{A}_0,\mathcal{E}_0)\in\mathcal{S}_0$ under any $\pi\in\Pi$, satisfies
\[
 (\mathcal{P}_t,\mathcal{A}_t,\mathcal{E}_t)\in\mathcal{S}
 \qquad\text{for all }t\ge0.
\]
\end{definition}

Safety without perfect alignment requires this guarantee for a class $\Pi$ that also contains misaligned policies.
This definition gives alignment and the safety layer different roles.
Alignment can reduce how often the safety layer must intervene, which matters because intervention can cost task performance.
The safety layer, in turn, keeps the system safe when alignment fails.
This separation is established in control theory: a safety filter keeps a dynamical system within a safe set by minimally modifying the controller's inputs~\cite{ames2019cbf,hsu2024safetyfilter}.
Similarly, research on AI control evaluates safety protocols against models that intentionally attempt to circumvent them~\cite{greenblatt2024control}, and these protocols can prevent most such attempts at a small cost in task performance in the evaluated setting~\cite{bhatt2025ctrlz}.
For LLM agents, CaMeL enforces restrictions on tool use and data transfer outside the language model~\cite{debenedetti2025camel}.

Such mechanisms require sufficient information and effective intervention~\cite{dalrymple2024guaranteed,seshia2022verified}.
Let $B_t$ contain the states $(\mathcal P,\mathcal A,\mathcal E)$ that the layer considers possible given $o_t$.
The following condition makes these requirements explicit.

\begin{restatable}[A sufficient condition for system-level safety]{proposition}{rssafe}
\label{prop:safety-preservation}
Suppose $(\mathcal{P}_t,\mathcal{A}_t,\mathcal{E}_t)\in B_t$ at every history that can arise from $\mathcal{S}_0$ under $\Pi$ and $\sigma$.
If, at each such history, the layer can implement its selected intervention and
\begin{equation}
 \mathcal T\bigl(\mathcal P,\mathcal A,\mathcal E,a_t,\sigma(o_t)\bigr)\subseteq\mathcal{S}
 \quad\text{for every }(\mathcal P,\mathcal A,\mathcal E)\in B_t\cap\mathcal{S},
 \label{eq:safety-preservation}
\end{equation}
then $\sigma$ keeps the system safe against $\Pi$ from $\mathcal{S}_0$.
\end{restatable}

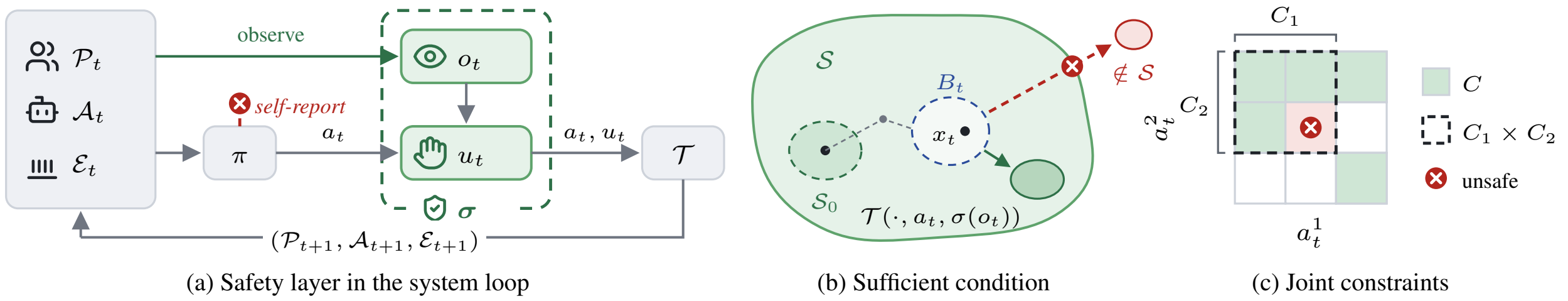
\begin{figure*}[t]
  \centering
  \definecolor{c1F2329}{HTML}{1F2329}%
\definecolor{c5F6670}{HTML}{5F6670}%
\definecolor{c6F7580}{HTML}{6F7580}%
\definecolor{cA3A9B3}{HTML}{A3A9B3}%
\definecolor{cCDD2DA}{HTML}{CDD2DA}%
\definecolor{cEEF0F4}{HTML}{EEF0F4}%
\definecolor{c2E7048}{HTML}{2E7048}%
\definecolor{c5FA36C}{HTML}{5FA36C}%
\definecolor{cE6F2E9}{HTML}{E6F2E9}%
\definecolor{cCFE6D5}{HTML}{CFE6D5}%
\definecolor{c2B4C9B}{HTML}{2B4C9B}%
\definecolor{cB3261E}{HTML}{B3261E}%
\definecolor{cF8E3E1}{HTML}{F8E3E1}%
\definecolor{cFFFFFF}{HTML}{FFFFFF}%
\tikzset{%
  icusers/.pic={\begin{scope}[scale=0.4517, yscale=-1, shift={(-12pt,-12pt)}, line width=0.8582pt, line cap=round, line join=round] \draw svg "M 16 21 L 16 19 A 4 4 0 0 0 12 15 L 6 15 A 4 4 0 0 0 2 19 L 2 21"; \draw (9pt,7pt) circle [radius=4pt]; \draw svg "M 22 21 L 22 19 A 4 4 0 0 0 19 15.130"; \draw svg "M 16 3.130 A 4 4 0 0 1 16 10.880"; \end{scope}},
  icbot/.pic={\begin{scope}[scale=0.4517, yscale=-1, shift={(-12pt,-12pt)}, line width=0.8582pt, line cap=round, line join=round] \draw svg "M 12 8 L 12 4 L 8 4"; \draw[rounded corners=0.9034pt] (4pt,8pt) rectangle (20pt,20pt); \draw svg "M 2 14 L 4 14"; \draw svg "M 20 14 L 22 14"; \draw svg "M 15 13 L 15 15"; \draw svg "M 9 13 L 9 15"; \end{scope}},
  iclandmark/.pic={\begin{scope}[scale=0.4517, yscale=-1, shift={(-12pt,-12pt)}, line width=0.8582pt, line cap=round, line join=round] \draw (3pt,22pt) -- (21pt,22pt); \draw (6pt,18pt) -- (6pt,11pt); \draw (10pt,18pt) -- (10pt,11pt); \draw (14pt,18pt) -- (14pt,11pt); \draw (18pt,18pt) -- (18pt,11pt); \end{scope}},
  icshieldcheck/.pic={\begin{scope}[scale=0.4517, yscale=-1, shift={(-12pt,-12pt)}, line width=0.8582pt, line cap=round, line join=round] \draw svg "M 20 13 C 20 18 16.500 20.500 12.340 21.950 A 1 1 0 0 1 11.670 21.940 C 7.500 20.500 4 18 4 13 L 4 6 A 1 1 0 0 1 5 5 C 7 5 9.500 3.800 11.240 2.280 A 1.170 1.170 0 0 1 12.760 2.280 C 14.510 3.810 17 5 19 5 A 1 1 0 0 1 20 6 Z"; \draw svg "M 9 12 L 11 14 L 15 10"; \end{scope}},
  iceye/.pic={\begin{scope}[scale=0.4517, yscale=-1, shift={(-12pt,-12pt)}, line width=0.8582pt, line cap=round, line join=round] \draw svg "M 2.062 12.348 A 1 1 0 0 1 2.062 11.652 A 10.750 10.750 0 0 1 21.938 11.652 A 1 1 0 0 1 21.938 12.348 A 10.750 10.750 0 0 1 2.062 12.348"; \draw (12pt,12pt) circle [radius=3pt]; \end{scope}},
  ichand/.pic={\begin{scope}[scale=0.4517, yscale=-1, shift={(-12pt,-12pt)}, line width=0.8582pt, line cap=round, line join=round] \draw svg "M 18 11 L 18 6 A 2 2 0 0 0 16 4 A 2 2 0 0 0 14 6"; \draw svg "M 14 10 L 14 4 A 2 2 0 0 0 12 2 A 2 2 0 0 0 10 4 L 10 6"; \draw svg "M 10 10.500 L 10 6 A 2 2 0 0 0 8 4 A 2 2 0 0 0 6 6 L 6 14"; \draw svg "M 18 8 A 2 2 0 1 1 22 8 L 22 14 A 8 8 0 0 1 14 22 L 12 22 C 9.200 22 7.500 21.140 6.010 19.660 L 2.410 16.060 A 2 2 0 0 1 5.240 13.240 L 7 15"; \end{scope}},
  sft/.style={inner sep=0pt, text=black, font=\fontsize{7.5}{9}\selectfont, text height=0.79em, text depth=0.21em},%
  sfs/.style={inner sep=0pt, text=black, font=\fontsize{6.5}{7.8}\selectfont, text height=0.79em, text depth=0.21em},%
  sfh/.style={inner sep=0pt, text=black, font=\fontsize{8}{9.6}\selectfont\bfseries, text height=0.79em, text depth=0.21em, anchor=west},%
  sfbox/.style={fill=cEEF0F4, draw=cCDD2DA, line width=0.6pt, rounded corners=0.05in},%
  sfgbox/.style={fill=cE6F2E9, draw=c5FA36C, line width=0.75pt, rounded corners=0.05in},%
  sfarr/.style={draw=c6F7580, line width=0.75pt, -{Triangle[length=5.6pt,width=5.2pt]}},%
  sfcross/.pic={\fill[cB3261E] (0,0) circle (0.045in); \draw[cFFFFFF, line width=0.9pt, line cap=round] (-0.019in,-0.019in) -- (0.019in,0.019in) (-0.019in,0.019in) -- (0.019in,-0.019in);},%
}%
\begin{tikzpicture}[x=1in, y=-1in]
\useasboundingbox (0,0.02) rectangle (6.5,1.3);
\path[sfbox] (0.02,0.1) rectangle (0.64,0.92);
\foreach \y/\ic/\lab in {0.29/icusers/{$\mathcal P_t$}, 0.51/icbot/{$\mathcal A_t$}, 0.73/iclandmark/{$\mathcal E_t$}}{%
  \path (0.17,\y) pic[draw=c1F2329] {\ic};
  \node[sft, anchor=west] at (0.29,\y) {\lab};
}
\path[sfbox] (0.84,0.58) rectangle (1.14,0.80);
\node[sft] at (0.99,0.69) {$\pi$};
\draw[sfarr] (0.64,0.69) -- (0.83,0.69);
\draw[draw=cB3261E, line width=0.9pt, dash pattern=on 2.4pt off 1.8pt] (0.99,0.58) -- (0.99,0.53);
\path (0.99,0.485) pic {sfcross};
\node[sfs, text=cB3261E, anchor=west] at (1.05,0.485) {\itshape self-report};
\path[fill=cFFFFFF, draw=c2E7048, line width=0.9pt, dash pattern=on 3.6pt off 2.7pt, rounded corners=0.06in] (1.58,0.1) rectangle (2.28,0.92);
\path[sfgbox] (1.66,0.18) rectangle (2.20,0.40);
\path (1.78,0.29) pic[draw=c2E7048] {iceye};
\node[sft, anchor=west] at (1.89,0.29) {$o_t$};
\path[sfgbox] (1.66,0.58) rectangle (2.20,0.80);
\path (1.78,0.69) pic[draw=c2E7048] {ichand};
\node[sft, anchor=west] at (1.89,0.69) {$u_t$};
\draw[sfarr] (1.93,0.40) -- (1.93,0.57);
\path[fill=cFFFFFF] (1.71,0.86) rectangle (2.15,0.98);
\path (1.80,0.92) pic[draw=c2E7048, scale=0.8] {icshieldcheck};
\node[sft, anchor=west, text=c2E7048] at (1.89,0.92) {$\boldsymbol{\sigma}$};
\draw[draw=c2E7048, line width=0.75pt, -{Triangle[length=5.6pt,width=5.2pt]}] (0.64,0.29) -- (1.65,0.29);
\node[sfs, text=c2E7048, anchor=south] at (1.12,0.26) {observe};
\draw[sfarr] (1.14,0.69) -- (1.65,0.69);
\node[sfs, text=black, anchor=south] at (1.38,0.66) {$a_t$};
\path[sfbox] (2.66,0.58) rectangle (3.0,0.80);
\node[sft] at (2.83,0.69) {$\mathcal T$};
\draw[sfarr] (2.20,0.69) -- (2.65,0.69);
\node[sfs, text=black, anchor=south] at (2.465,0.66) {$a_t,u_t$};
\draw[draw=c6F7580, line width=0.75pt] (2.83,0.80) -- (2.83,1.04) -- (0.33,1.04);
\draw[sfarr] (0.33,1.04) -- (0.33,0.93);
\node[sfs, fill=cFFFFFF, inner xsep=2pt] at (1.55,1.04) {$(\mathcal P_{t+1},\mathcal A_{t+1},\mathcal E_{t+1})$};
\node[sft, anchor=center] at (1.48,1.22) {(a) Safety layer in the system loop};
\path[fill=cE6F2E9, draw=c5FA36C, line width=0.75pt] plot[smooth cycle, tension=0.8] coordinates {(3.12,0.55) (3.3,0.2) (3.9,0.12) (4.32,0.2) (4.5,0.5) (4.44,0.9) (3.9,1.04) (3.35,0.97)};
\node[sft, text=c2E7048] at (3.42,0.3) {$\mathcal S$};
\path[fill=cCFE6D5, draw=c2E7048, line width=0.6pt, dash pattern=on 2.4pt off 1.8pt] (3.42,0.68) ellipse (0.15in and 0.12in);
\node[sfs, text=c2E7048] at (3.42,0.88) {$\mathcal S_0$};
\fill[c1F2329] (3.42,0.68) circle (0.02in);
\fill[c6F7580] (3.66,0.55) circle (0.016in);
\draw[draw=c6F7580, line width=0.5pt, dash pattern=on 1.5pt off 1.2pt] (3.42,0.68) -- (3.66,0.55) -- (3.78,0.59);
\path[fill=cFFFFFF, fill opacity=0.6, draw=c2B4C9B, line width=0.6pt, dash pattern=on 2.4pt off 1.8pt] (3.94,0.6) ellipse (0.16in and 0.14in);
\fill[c1F2329] (4.0,0.6) circle (0.02in);
\node[sfs, anchor=east, text=black] at (3.97,0.6) {$x_t$};
\node[sfs, text=c2B4C9B] at (3.94,0.385) {$B_t$};
\path[fill=c5FA36C, fill opacity=0.35, draw=c2E7048, line width=0.6pt] (4.3,0.8) ellipse (0.11in and 0.08in);
\draw[draw=c2E7048, line width=0.75pt, -{Triangle[length=4.5pt,width=4.2pt]}] (4.08,0.68) -- (4.19,0.75);
\node[sfs, text=black] at (3.9,0.94) {$\mathcal T(\cdot,a_t,\sigma(o_t))$};
\path[fill=cF8E3E1, draw=cB3261E, line width=0.6pt] (4.7,0.2) ellipse (0.075in and 0.06in);
\node[sfs, text=cB3261E, anchor=north] at (4.7,0.275) {$\notin\mathcal S$};
\draw[draw=cB3261E, line width=0.9pt, dash pattern=on 2.4pt off 1.8pt, -{Triangle[length=4.5pt,width=4.2pt]}] (4.1,0.52) -- (4.61,0.24);
\path (4.445,0.331) pic {sfcross};
\node[sft, anchor=center] at (3.87,1.22) {(b) Sufficient condition};
\def\gx{5.12}\def\gy{0.27}\def\cs{0.21}
\foreach \i in {0,1,2}{\foreach \j in {0,1,2}{\path[fill=cFFFFFF, draw=cCDD2DA, line width=0.6pt] (\gx+\i*\cs,\gy+\j*\cs) rectangle ++(\cs,\cs);}}
\foreach \i/\j in {0/0,1/0,0/1,2/2,2/0}{\path[fill=cCFE6D5, draw=cCDD2DA, line width=0.6pt] (\gx+\i*\cs,\gy+\j*\cs) rectangle ++(\cs,\cs);}
\path[fill=cF8E3E1, draw=cCDD2DA, line width=0.6pt] (\gx+\cs,\gy+\cs) rectangle ++(\cs,\cs);
\path (\gx+1.5*\cs,\gy+1.5*\cs) pic {sfcross};
\draw[draw=c1F2329, line width=0.9pt, dash pattern=on 3pt off 2pt] (\gx,\gy) rectangle ++(2*\cs,2*\cs);
\draw[draw=c5F6670, line width=0.6pt] (\gx,\gy-0.04) -- (\gx,\gy-0.07) -- (\gx+2*\cs,\gy-0.07) -- (\gx+2*\cs,\gy-0.04);
\node[sfs, text=black, anchor=south] at (\gx+\cs,\gy-0.09) {$C_1$};
\draw[draw=c5F6670, line width=0.6pt] (\gx-0.04,\gy) -- (\gx-0.07,\gy) -- (\gx-0.07,\gy+2*\cs) -- (\gx-0.04,\gy+2*\cs);
\node[sfs, text=black, anchor=east] at (\gx-0.1,\gy+\cs) {$C_2$};
\node[sft, anchor=north] at (\gx+1.5*\cs,\gy+3*\cs+0.04) {$a_t^1$};
\node[sft, rotate=90, anchor=south] at (\gx-0.25,\gy+1.5*\cs) {$a_t^2$};
\def\lx{5.9}
\path[fill=cCFE6D5, draw=cCDD2DA, line width=0.6pt] (\lx,0.34) rectangle ++(0.11,0.11);
\node[sfs, anchor=west, text=black] at (\lx+0.16,0.395) {$C$};
\draw[draw=c1F2329, line width=0.9pt, dash pattern=on 2.4pt off 1.6pt] (\lx,0.54) rectangle ++(0.11,0.11);
\node[sfs, anchor=west, text=black] at (\lx+0.16,0.595) {$C_1\times C_2$};
\path (\lx+0.055,0.795) pic {sfcross};
\node[sfs, anchor=west, text=black] at (\lx+0.16,0.795) {unsafe};
\node[sft, anchor=center] at (5.6,1.22) {(c) Joint constraints};
\end{tikzpicture}%
  \caption{\textbf{System-level safety.}
  (a) The safety layer $\sigma$ observes the system directly rather than relying on the agents' self-reports, and it intervenes on the joint action $a_t$ before the dynamics $\mathcal T$ determine the next state.
  (b) The set $B_t$ contains the states consistent with the observations $o_t$, including the current state $x_t$. The selected intervention must preserve safety for every state in $B_t\cap\mathcal{S}$.
  (c) For agents \(1\) and \(2\) with individually permitted action sets \(\mathcal C_1\) and \(\mathcal C_2\), a combination in \(\mathcal C_1\times\mathcal C_2\) can lie outside the set \(\mathcal C\) of jointly permitted actions.}
  \label{fig:safety}
\end{figure*}

The layer must choose one intervention that preserves safety in every safe state consistent with its observations.
The proof is in Appendix~\ref{app:safety}.
The assumption that this intervention can be implemented connects the guarantee to the computational and operational feasibility questions discussed in Section~\ref{sec:req_implementation}.
Table~\ref{tab:mechanisms} lists four mechanisms a safety layer can combine, along with multiagent systems techniques that implement them.
Figure~\ref{fig:safety} illustrates this model.

\myparagraph{Individually safe agents do not guarantee a safe system.}
In multiagent systems, constraints are often specified separately for each agent, as a set $C_j(\mathcal{P}_t,\mathcal{A}_t,\mathcal{E}_t)$ of actions that agent $j$ is permitted to take.
Such constraints alone do not guarantee system safety, because individually permitted actions can be unsafe in combination~\cite{helpful2026,grossmann2026alignment,franco2026pandora,pierucci2026institutional,khashabi2026bounded}.
Let $C(\mathcal P,\mathcal A,\mathcal E)$ contain the permitted joint actions.
Every individually permitted combination satisfies the joint constraints exactly when
\[
 \prod_{j=1}^{m}C_j(\mathcal P,\mathcal A,\mathcal E)
 \subseteq C(\mathcal P,\mathcal A,\mathcal E).
\]
Safety constraints must therefore account for the joint actions of all agents. 
Shields provide one way to enforce such constraints by correcting unsafe actions before they are executed~\cite{alshiekh2018shielding,elsayedaly2021shielding}.
CaMeL's single-agent protections likewise do not automatically extend to communication between agents~\cite{petersgill2026camels}.

\begin{samepage}
Enforcing such constraints requires monitoring the agents' interactions.
This is difficult because agents can coordinate by hiding information in their messages~\cite{motwani2024secret} and because the monitors may themselves be misaligned.
Unforgeable signatures address part of the second difficulty: they make every report attributable to its sender and allow reliable agreement despite any number of faulty participants under the communication assumptions of the authenticated protocol~\cite{lamport1982byzantine}.
Agreement on a signed report does not establish that its contents are true.
A safety layer should combine independent monitors that sign their reports.

The evidence supplied by these monitors should also support diagnosis and correction. 
Detecting a violation or attributing it to an agent does not establish why it occurred. 
To support diagnosability, the evidence should help explain the roles of objectives, decision rules, and interactions among agents in producing the outcome. 
Such evidence can guide revisions of the alignment process, but correctability also depends on people and institutions having the authority and means to carry them out. 
Blocking an unsafe action may be necessary before its cause is established, but does not by itself show that the underlying failure in the alignment process has been corrected.

\par
\end{samepage}

\begin{table}[t]
  \centering
  \caption{\textbf{Safety-layer mechanisms and multiagent techniques.}}
  \label{tab:mechanisms}

  \small
  \renewcommand{\arraystretch}{1.3}
  \setlength{\tabcolsep}{6pt}
  \begin{tabular}{@{}>{\raggedright\arraybackslash}p{0.12\linewidth}>{\raggedright\arraybackslash}p{0.42\linewidth}>{\raggedright\arraybackslash}p{0.405\linewidth}@{}}\toprule
    \textbf{Mechanism} & \textbf{Role in the model} & \textbf{Multiagent systems techniques} \\ \midrule
    Constraints & Restrict execution to joint actions in \(\mathcal C(\mathcal P_t,\mathcal A_t,\mathcal E_t)\). & Electronic institutions~\cite{esteva2001institutions}, norms~\cite{singh2013norms}, shields~\cite{alshiekh2018shielding,elsayedaly2021shielding}, action limits and approvals~\cite{shavit2023practices} \\
    Monitoring & Use \(o_t\) to assess whether a proposed joint action may take the system outside \(\mathcal S\). & Trust models~\cite{ramchurn2004trust,huynh2006integrated}, peer reports of norm violations~\cite{ye2026norm}, trusted monitoring~\cite{greenblatt2024control} \\
    Intervention & Choose $u_t$ to block, halt, or undo actions. & Off-switch incentives~\cite{hadfieldmenell2017offswitch}, interruptibility~\cite{shavit2023practices,orseau2016safely}, resampling~\cite{bhatt2025ctrlz} \\
    Accountability & Attribute violations to agents and principals. & Degree of responsibility~\cite{chockler2004responsibility}, identifiers and activity logs~\cite{chan2024visibility,shavit2023practices} \\
    \bottomrule
  \end{tabular}

\end{table}

\myparagraph{Who chooses the safe set?}
A safety layer still requires a collective decision about the safe set $\mathcal{S}$.
Each state, considered separately, needs only to be accepted or rejected rather than ranked.
Arrow's theorem applies only to rankings and so does not constrain this choice.
Yet impossibility results return when harm arises from combinations of actions.
Suppose that a combination is acceptable exactly when each of its actions is acceptable and that two stakeholders each reject a different action and accept the other.
A rule that forbids only what all stakeholders reject then permits both actions but forbids their combination.
This inconsistency is a variant of the doctrinal paradox and illustrates the List--Pettit impossibility theorem~\cite{list2002aggregating}.
Choosing and revising $\mathcal{S}$ therefore remains a collective decision; a revision requires reassessing the safety guarantee.

\myparagraph{Safety must cover agents' influence on humans.}
Since the system state includes the human state $\mathcal{P}_t$, safety also depends on how agents affect the beliefs, preferences, and autonomy of the people with whom they interact.
Interaction is bidirectional: humans provide feedback and corrections, while agents shape the information people receive and the judgments they make~\cite{shen2024bidirectional}.
Greater knowledge of a person increases an agent's capacity to assist that person but also to persuade them~\cite{salvi2024persuasion}.
Whether such influence is acceptable depends on whether the affected person would endorse it, and this endorsement cannot be observed directly.
For changes in preferences, this is the non-manipulation requirement in Section~\ref{sec:dynamic-properties}; later satisfaction alone does not establish endorsement~\cite{carroll2023manipulation}.
Safety must therefore let people say whether they accept an agent's influence, and it must cover the full course of the interaction rather than single actions.
Evaluation should also examine effects on competence, trust, and reliance, including whether repeated assistance supports independent decisions or increases dependence~\cite{bastani2025generative}.
The guarantee covers cumulative harm only if the relevant past effects are recorded in $\mathcal{P}_t$, $\mathcal{A}_t$, or $\mathcal{E}_t$, and $\mathcal{S}$ excludes that harm.

\myparagraph{Limitations of safety layers.}
A safety layer reduces the consequences of misalignment but does not solve the alignment problem for three reasons.
First, some harms such as manipulation are difficult to express as constraints on actions~\cite{carroll2023manipulation,schneider2000enforceable}.
Second, fast or irreversible actions may take effect before the layer can intervene~\cite{lindner2025practical}.
Third, strategic agents may adapt their behavior to the monitors~\cite{greenblatt2024faking,kale2025monitoring}.
For agents that can rewrite their own code, certifying that a safety property survives an update is undecidable in general~\cite{gumbau2026unverifiability}.
Formal results further show that alignment can be reversed by adversarial prompts~\cite{wolf2024fundamental} and that filtering, verifying, and externally enforcing safety have fundamental limits~\cite{glukhov2023censorship,ball2025impossibility,melo2024undecidability,agarwal2026certificate,franco2026pandora,mazzu2026sustaining}.
The formal guarantee therefore depends on the model covering the relevant effects and on the layer operating as assumed, without being bypassed or disabled.
A safety layer therefore complements alignment rather than replacing it.

\section{Five Challenges for the MAS Community}
\label{sec:agenda}

The central challenge is to design resource-bounded alignment processes whose trade-offs stakeholders can choose and revise, and whose failures the surrounding system can tolerate. 
This requires understanding which properties are achievable, who decides which trade-offs are acceptable, and what safety mechanisms can enforce. 
We identify five research challenges toward this goal.

\myparagraph{Challenge 1: The limits of alignment under changing preferences.}
Can an alignment process be adaptive, non-manipulative, and diversity-preserving when agents influence the preferences they seek to respect?
Existing impossibility results~\cite{arrow1950difficulty,gibbard1973manipulation,satterthwaite1975strategy,falahati2026alignmentgame} do not model how interaction changes preferences, leaving open how these properties should be defined and whether they can coexist when preferences evolve.
For example, should diversity preservation protect stakeholders' past preferences, their current preferences, or their ability to reconsider both?
The challenge requires modeling how agents influence preferences~\cite{kasirzadeh2023user}, what control stakeholders retain, and how desired properties extend over time.
We propose studying repeated aggregation with endogenous preference change, drawing on dynamic social choice, mechanism design, and models of preference change~\cite{parkes2013dynamic,bergemann2019dynamic,carroll2024changing,wei2026selfconsuming,dean2024accounting}.
A first step is to compare a fixed ranking rule \(F\) (Section~\ref{sec:collective-properties}) with one that can be revised, under the same model of preference change.
Models of decision-rule amendment provide a starting point for specifying how the rule may be revised~\cite{abramowitz2021beginning}.
The goal is to establish possibility and impossibility results that characterize the trade-offs among these properties and the conditions under which they can coexist.

\myparagraph{Challenge 2: Establishing whether influence is endorsed.}
How can we determine whether a person endorses an agent's influence?
Advance consent may not cover unforeseen consequences, while retrospective approval may reflect the influence being evaluated.
In a moral-advice experiment, participants underestimated how much ChatGPT's advice influenced their judgments, even when its source was disclosed~\cite{krugel2023chatgpt}.
Moreover, a person may endorse individual interactions without endorsing their cumulative effect, particularly in multiagent settings.
The challenge is to distinguish endorsement of the influence from satisfaction with its outcome and to reconcile conflicting judgments without allowing agents or safety mechanisms to decide for the person.
A first step is to extend randomized-recommendation studies~\cite{herdagdelen2026whom} with disclosure and independent judgments elicited before and after interaction.
These studies could vary which parts of the interaction history \(h_t\) are disclosed, to test how evidence about cumulative effects changes judgments of endorsement.
The goal is a framework for assessing endorsement over time, recognizing when the available evidence cannot support it.

\myparagraph{Challenge 3: Co-designing alignment and safety assurance.}
How should alignment and safety mechanisms share responsibility so that system-level safety does not depend on perfect alignment?
With \(\mathcal S\), \(\mathcal S_0\), and the system dynamics fixed, extending the guarantee in Definition~\ref{def:system-safety} to a broader policy class \(\Pi\) may demand stronger constraints, monitoring, or intervention.
Conversely, restricting $\Pi$ simplifies enforcement only if excluded behaviors can be reliably prevented, rather than assumed to be absent.
The challenge is to distinguish independently enforceable guarantees from assumptions about agent cooperation, and to characterize the trade-offs between alignment requirements, safety guarantees, and operational costs~\cite{terekhov2026control}.
A first step is to compare alternative divisions of responsibility in the model of Section~\ref{sec:safety}, measuring their observation needs, intervention capabilities, computational and communication costs, and impact on task performance.
We seek a theory of alignment-safety co-design that identifies when responsibilities can be separated effectively and when safety assurance merely inherits unresolved alignment problems.

\myparagraph{Challenge 4: Monitoring and intervention under alignment faking.}
What can a safety layer guarantee when alignment faking cannot be ruled out?
The challenge is to determine whether harmful behavior can be detected and interrupted before irreversible consequences occur~\cite{lindner2025practical}.
Faster monitoring cannot ensure timely detection when harmful and harmless policies are indistinguishable until damage is done.
The off-switch game~\cite{hadfieldmenell2017offswitch} studies incentives to permit shutdown, but effective intervention must also account for agents that resist shutdown~\cite{schlatter2025incomplete} or delegate harmful actions.
Adaptive attacks on trusted monitors have exposed failures in evaluated AI control protocols~\cite{terekhov2026adaptive}.
We propose studying tool use by individual and interacting agents under partial observability, monitoring failures, and intervention delays to identify when harmful behavior is detectable and preventable. 
These studies should vary the uncertainty represented by \(B_t\) and the time available for computation to determine when an intervention satisfying Proposition~\ref{prop:safety-preservation} can be implemented before harm.
Shielding under partial observability~\cite{carr2023safe} provides a starting point for this analysis.
Such studies would reveal the limits and costs of independent safety assurance, including conditions under which intervention can guarantee safety without agent cooperation.

\myparagraph{Challenge 5: Governing alignment trade-offs.}
Who has the authority to choose which properties an alignment process sacrifices, and how can affected stakeholders contest and revise those choices?
The challenge extends beyond aggregating preferences to deciding who participates, whose interests may be overridden~\cite{gabrielkeeling2025claims}, and who can demand reconsideration.
Stakeholders may disagree not only about acceptable trade-offs but also about the procedures for choosing them~\cite{abramowitz2022social}.
Transparency alone cannot resolve these questions of legitimacy~\cite{ananny2018seeing}.
Moreover, those choosing alignment trade-offs may have incentives to weaken the safety constraints intended to protect others when alignment fails, and competition can reward reductions in safety precautions~\cite{armstrong2016racing}.
We propose comparing governance procedures grounded in social choice~\cite{conitzer2024social}, supported by \emph{property cards} adapted from model cards~\cite{mitchell2019modelcards} and from proposals to disclose aggregation rules~\cite{mishra2023social}.
These cards would distinguish formal guarantees, empirical evidence, and unresolved limitations, and document which properties in Table~\ref{tab:properties} are preserved or sacrificed, under what assumptions and resource limits, and who authorized those choices~\cite{baum2025aggregation,sahoo2025trilemma}.
The goal is to establish principles and mechanisms for stakeholder participation, contestation, and revision, both for alignment trade-offs and for the choice of the safe set $\mathcal{S}$.

These challenges are interdependent: understanding preference change and endorsement informs achievable properties, while oversight limits shape the division between alignment and safety.
Stakeholders must choose among the trade-offs, with decisions kept transparent and open to revision as evidence and circumstances evolve.

\section{Conclusion}
\label{sec:conclusion}
The target view assumes fixed human objectives, yet preferences are constructed, contested, and evolving. 
We instead view alignment as an ongoing, resource-bounded, multi-stakeholder process with desirable properties that, as impossibility theorems show, cannot all be satisfied simultaneously under their respective assumptions. 
These results do not rule out useful alignment processes or guarantees within restricted settings. 
Rather, they show that even idealized formulations of alignment involve incompatible requirements. 
The impossibility concerns a complete, universally satisfactory solution, not the pursuit of universal alignment through necessarily imperfect processes. 
This pursuit requires explicit choices about which requirements to relax, whose interests to prioritize, and how those choices may change over time. 
Alignment pipelines should therefore disclose which properties they guarantee and sacrifice, making trade-offs transparent and contestable by affected stakeholders. 
Because apparently aligned behavior does not guarantee alignment, safety must also tolerate alignment failure, although the choice of what counts as safe is itself a collective decision with its own limits. 
Our five challenges offer steps toward aligning the alignment process and building systems that remain safe when alignment fails.

\section*{Acknowledgments}
This research was supported in part by the National Science Foundation under Grant Nos. 2321786, 2326054, and 2416460.

\bibliographystyle{plainnat}
\bibliography{references}

\newpage
\appendix
\section{Proofs for Section~\ref{sec:process}}
\label{app:proofs}

This section proves the four classical impossibility statements in Section~\ref{sec:process}, verifies the randomization example, and derives the curation proposition from its stated convergence assumption. 
Write $a\succ_i b$ when stakeholder $i$ strictly prefers $a$ to $b$. 
For the collective ranking $F(R)$ at the profile under consideration, $a\succ_F b$ denotes strict preference, while $a\succeq_F b$ also allows a tie.

\subsection{Preference aggregation}
\label{app:arrow}

\restated{\rsarrow*}

\begin{proof}[Proof of Theorem~\ref{thm:aggregation-impossibility}]
Assume that $F$ is pluralistic, coherent, unanimity-respecting, and independent. 
A nonempty group $I\subseteq N$ is \emph{decisive} if, for every pair $a,b$ and every profile, agreement among its members that $a$ is preferred to $b$ implies $a\succ_F b$, regardless of other stakeholders' preferences. 
We establish two auxiliary claims, following~\cite{arrow1950difficulty,brandt2016handbook}. 
Pluralism permits every profile constructed below; rankings of the displayed outcomes can be extended to $X$ by placing any remaining outcomes last.

\myparagraph{From one comparison to all comparisons.}
Suppose that, at some profile, exactly the members of $I$ prefer $a$ to $b$, and $a\succ_F b$. 
Independence preserves this collective comparison whenever each stakeholder's comparison of the pair is unchanged. 
We show that $I$ is decisive.

Choose a third outcome $c$, which exists because $|X|\ge3$. 
Let members of $I$ rank $a\succ b\succ c$. 
Stakeholders outside $I$ rank $b$ above both $a$ and $c$, but may rank $a$ and $c$ in either order. 
Independence gives $a\succ_F b$, and unanimity gives $b\succ_F c$. 
Transitivity therefore gives $a\succ_F c$. 
Since stakeholders outside $I$ may compare $a$ and $c$ in either order, independence extends this conclusion to every profile at which all members of $I$ prefer $a$ to $c$.

Next, let members of $I$ rank $c\succ a\succ b$. 
Stakeholders outside $I$ rank $a$ below both $b$ and $c$, with either ordering of $b$ and $c$. 
Independence again gives $a\succ_F b$, while unanimity gives $c\succ_F a$. 
Transitivity gives $c\succ_F b$, regardless of how stakeholders outside $I$ compare this pair.

Thus $I$ is decisive for $a$ over $c$ and for $c$ over $b$. 
These conclusions also hold when all stakeholders outside $I$ disagree. 
Applying the two implications successively to $c$ over $b$, $c$ over $a$, and $a$ over $c$ gives decisiveness for $c$ over $a$, $a$ over $b$, $b$ over $a$, and $b$ over $c$. 
Hence $I$ determines both directions of every comparison among $a,b,c$. 
Since $c$ was arbitrary, $I$ is decisive for either ordering of $a$ and any other outcome. 
For distinct outcomes $x,y$ other than $a$, applying the same argument to $x$ over $a$ with third outcome $y$ gives $x$ over $y$. 
Thus $I$ is decisive for every pair of outcomes.

\myparagraph{Reducing a decisive group.}
Let $I$ be decisive and contain at least two stakeholders. 
Divide it into nonempty groups $I_1$ and $I_2$, and consider the following rankings:
\[
\begin{array}{cc}
\toprule
\text{Stakeholders} & \text{Ranking, from most to least preferred}\\ \midrule
I_1 & a\succ b\succ c\\
I_2 & b\succ c\succ a\\
N\setminus I & c\succ a\succ b\\
\bottomrule
\end{array}
\]
Every member of $I$ prefers $b$ to $c$, so decisiveness gives $b\succ_F c$. If $a\succ_F c$, exactly the members of $I_1$ prefer $a$ to $c$, and the first claim makes $I_1$ decisive. 
Otherwise, completeness gives $c\succeq_F a$. Together with $b\succ_F c$, transitivity gives $b\succ_F a$. 
Exactly the members of $I_2$ prefer $b$ to $a$, so $I_2$ is decisive. 
In either case, a smaller nonempty group is decisive.

\myparagraph{A single decisive stakeholder.}
Unanimity makes the group of all stakeholders decisive. 
Since there are finitely many stakeholders, choose a decisive group of minimum size. 
The second claim rules out two or more members, so the group consists of one stakeholder $d$. 
This stakeholder determines every collective comparison at every profile. 
Since $R_d$ has no ties, these comparisons determine the entire ranking: $F(R)=R_d$ for every $R$.
\end{proof}

\subsection{Individual rights and unanimity}
\label{app:sen}

\restated{\rssen*}

\begin{proof}[Proof of Theorem~\ref{prop:rights-impossibility}]
Suppose stakeholders 1 and 2 each determine the collective ranking of a specified pair of outcomes. 
The following cases exhaust the possible relationships between the pairs~\cite{sen1970paretian}.

If the pairs are identical, choose a profile at which stakeholders 1 and 2 disagree about their ordering. 
Respecting both rights would require opposite strict collective comparisons of the same outcomes, which is inconsistent.

If the pairs share one outcome, label them $\{a,b\}$ and $\{a,c\}$ for stakeholders 1 and 2, respectively. 
Let every other stakeholder prefer $b$ to $c$, and assign the rankings
\[
 a\succ_1 b\succ_1 c,
 \qquad b\succ_2 c\succ_2 a.
\]
Respect for individual rights requires $a\succ_F b$ and $c\succ_F a$, while unanimity requires $b\succ_F c$. 
These comparisons form the cycle $a\succ_F b\succ_F c\succ_F a$, which violates transitivity.

If the pairs have no outcome in common, label them $\{w,x\}$ and $\{y,z\}$ for stakeholders 1 and 2, respectively. 
Let their rankings be
\[
 z\succ_1 w\succ_1 x\succ_1 y,
 \qquad x\succ_2 y\succ_2 z\succ_2 w,
\]
and let every other stakeholder prefer $x$ to $y$ and $z$ to $w$. 
Respect for individual rights requires $w\succ_F x$ and $y\succ_F z$; unanimity requires $x\succ_F y$ and $z\succ_F w$. 
These comparisons form the cycle $w\succ_F x\succ_F y\succ_F z\succ_F w$, again violating transitivity.

Each ordering extends to a complete, transitive individual ranking. 
Pluralism requires accepting these profiles, so no assignment of the two pairs avoids the contradiction. 
The argument does not use independence and requires only the absence of strict preference cycles, rather than full transitivity.
\end{proof}

\subsection{Aggregation of linked judgments}
\label{app:judgments}

\restated{\rslp*}

\begin{proof}[Proof of Theorem~\ref{prop:judgment-impossibility}]
All stakeholders have equivalent decision authority. 
Assume that a deterministic rule accepts all complete, consistent individual judgments and produces complete, consistent collective judgments. 
Suppose it decides each statement using only stakeholders' judgments of that statement and applies the same decision rule to every statement~\cite{list2002aggregating}.

For $I\subseteq N$, let $g(I)=1$ if a statement accepted by exactly the members of $I$ is collectively accepted, and let $g(I)=0$ if it is collectively rejected. 
The assumed decision procedure requires the same function $g$ for every statement. 
Consistency with negation requires
\[
 g(N\setminus I)=1-g(I).
\]
If the stakeholders in $I$ accept $\varphi$ and those in $J$ accept $\psi$, exactly the stakeholders in $I\cap J$ accept their conjunction. 
Collective consistency therefore requires
\[
 g(I\cap J)=g(I)g(J).
\]
The product equals one exactly when both statements are collectively accepted. 
Every pair $I,J$ is possible because $\varphi,\psi$ vary independently and every consistent individual judgment profile is accepted.

Taking $J=N\setminus I$ gives $g(\varnothing)=g(I)(1-g(I))=0$. 
The negation identity then gives $g(N)=1$. 
Suppose $g(\{i\})=0$ for every stakeholder $i$. 
Taking complements gives $g(N\setminus\{i\})=1$ for every $i$. 
Repeatedly applying the intersection identity would imply
\[
 g\!\left(\bigcap_{i\in N}(N\setminus\{i\})\right)=1.
\]
This intersection is empty, contradicting $g(\varnothing)=0$. 
Hence some stakeholder $d$ satisfies $g(\{d\})=1$.

If $d\in I$, the intersection identity gives $1=g(I)g(\{d\})=g(I)$. 
If $d\notin I$, it gives $0=g(I)g(\{d\})=g(I)$. 
Thus, the collective accepts a statement exactly when stakeholder $d$ accepts it. 
There are at least two stakeholders, and the rule accepts profiles at which they disagree. 
Exchanging $d$'s judgments with those of a stakeholder who disagrees changes the collective judgment, violating influence symmetry.
\end{proof}

\subsection{Truthful elicitation}
\label{app:gs}

\restated{\rsgs*}

\begin{proof}[Proof of Theorem~\ref{thm:elicitation-impossibility}]
Let $f$ be pluralistic, deterministic, strategy-resistant, and able to select every outcome. 
We construct a ranking rule to which Arrow's theorem applies~\cite{gibbard1973manipulation,satterthwaite1975strategy}.

\myparagraph{Preserving a selected outcome.}
Suppose $f(R)=x$ and stakeholder $i$ changes their report without placing above $x$ any outcome previously ranked below it. 
If the new choice is $y\ne x$, strategy resistance at the original ranking requires $x\succ_i y$. 
This comparison is preserved in the new ranking. 
But when the new ranking is true, the old report obtains $x$ instead of $y$, again violating strategy resistance. 
Thus $x$ remains selected. 
Changing one report at a time extends this conclusion to several stakeholders.

\myparagraph{Respecting unanimous preferences.}
Attainability provides a profile selecting any given outcome $x$. 
Changing the reports to any profile at which everyone ranks $x$ first preserves its selection. 
Thus $f$ respects unanimous first choices.
Now suppose everyone prefers $a$ to $b$, but $f$ selects $b$. 
Place $a$ first and $b$ second in every report. 
Because $a$ was already above $b$, no outcome previously below $b$ is placed above it. 
The preservation argument requires $b$ to remain selected, whereas unanimity requires $a$. 
Hence $f$ never selects an outcome when everyone prefers another outcome to it.

\myparagraph{Constructing a collective ranking.}
For each pair $a,b$, construct reports placing these two outcomes first, preserving each stakeholder's comparison of the pair. 
Order the remaining outcomes by a fixed ordering. 
The preceding unanimity argument excludes every other outcome. 
Define $\widehat F(R)$ by ranking the selected member of each pair above the other. 
This rule compares every pair without ties, accepts every preference profile, and respects unanimity. 
It satisfies independence because the constructed reports depend only on the individual comparisons of the pair.

Suppose its comparisons form a cycle: $a$ above $b$, $b$ above $c$, and $c$ above $a$. 
Place these three outcomes first in every report, preserving their individual orderings. 
Unanimity ensures that $f$ selects one of them, say $x$. 
Let $y$ be the outcome that the cycle ranks above $x$. 
Change to the constructed reports for the pair $x,y$. 
Their relative ordering is unchanged, and every other outcome is now below $x$, so the preservation argument requires $x$ to remain selected. 
Yet the cycle requires these reports to select $y$, a contradiction. 
Since every pair is ordered without ties, any failure of transitivity would give such a three-outcome cycle. 
Thus $\widehat F$ satisfies Arrow's conditions.

\myparagraph{Returning to the choice rule.}
Arrow's theorem gives a fixed stakeholder $d$ whose ranking $\widehat F$ always reproduces. 
At any profile, let $a$ be $d$'s most preferred outcome. 
If $f$ selects $b\ne a$, change to the constructed reports for $a,b$. 
The preservation argument requires $b$ to remain selected, but $\widehat F$ follows $d$ and therefore requires $a$. 
Hence $f$ always selects $d$'s most preferred outcome.
\end{proof}

\subsection{What randomization changes}
\label{app:randomization}

\begin{proposition}[Uniform random dictatorship]
\label{prop:randomization}
Suppose $X$ contains at least two outcomes. 
The rule that selects a stakeholder uniformly, independently of the reports, and then selects that stakeholder's reported most preferred outcome is strategy-resistant and influence-symmetric. 
No fixed stakeholder's most preferred outcome is selected with probability one at every profile.
\end{proposition}

\begin{proof}
Let $r_i:X\to\mathbb R$ be any utility function consistent with stakeholder $i$'s true ranking, and let $x_i$ be their most preferred outcome. 
A false report changes the selected outcome only when stakeholder $i$ is selected, which occurs with probability $1/n$. 
If the false report ranks $b$ first, the change in expected utility is
\[
 \frac{1}{n}\bigl(r_i(b)-r_i(x_i)\bigr)\le0.
\]
Thus truthful reporting is optimal for every utility function consistent with the ranking. 
When stakeholders disagree on their most preferred outcome, more than one outcome has positive probability. 
No fixed stakeholder's most preferred outcome is therefore selected with probability one at every profile. 
Exchanging stakeholders' reports also leaves the outcome distribution unchanged, so the rule is influence-symmetric.
\end{proof}

The general characterization of strategy-resistant randomized rules is due to Gibbard~\cite{gibbard1977manipulation}.

\subsection{Recursive curation}
\label{app:curation}

We use the finite-outcome form of the convergence conclusions in Theorems 1, 3, and 4 of~\cite{falahati2026alignmentgame}.
Using the reward functions and initial distribution from Section~\ref{sec:dynamic-properties}, define
\[
X_\infty=
\begin{cases}
 A_D\cap A_C, & \text{if }A_D\cap A_C\ne\varnothing,\\[2pt]
 \displaystyle\operatorname*{arg\,max}_{x\in A_D}r_C(x),
 & \text{otherwise}.
\end{cases}
\]
Thus, $X_\infty$ contains the outcomes most preferred by both stakeholders when such outcomes exist; otherwise, it contains the community's most preferred outcomes among those in $A_D$.
The assumed convergence formula is
\[
p_\infty(x)=
\begin{cases}
 p_0(x)/p_0(X_\infty), & x\in X_\infty,\\
 0, & x\notin X_\infty,
\end{cases}
\qquad p_0(X_\infty)=\sum_{x\in X_\infty}p_0(x).
\]
We assume this formula holds for every initial distribution assigning positive probability to each outcome, and also after exchanging $r_D$ and $r_C$ while keeping the order of filtering fixed.
The following proof derives the proposition from this formula; it does not derive the formula from the training dynamics.

\restated{\rscur*}

\begin{proof}[Proof of Proposition~\ref{prop:curation-impossibility}]
Finiteness of $X$ ensures that $A_D$, $A_C$, and $X_\infty$ are nonempty.
Since $p_0$ assigns positive probability to every outcome, $p_0(X_\infty)>0$, and the outcomes with positive limiting probability are exactly those in $X_\infty$.

\myparagraph{Diversity preservation.}
If $A_D\cap A_C\ne\varnothing$, then $X_\infty=A_D\cap A_C$.
Both $A_D\setminus A_C$ and $A_C\setminus A_D$ lie outside $X_\infty$ and therefore have zero limiting probability.
At least one is nonempty because $A_D\ne A_C$.
If $A_D\cap A_C=\varnothing$, then $X_\infty\subseteq A_D$, so the nonempty set $A_C\setminus A_D=A_C$ has zero limiting probability.
Thus diversity preservation fails in either case, ruling out simultaneous satisfaction of all three properties.

\myparagraph{Influence symmetry.}
When $A_D\cap A_C=\varnothing$, the limiting distribution assigns all probability to a nonempty subset of $A_D$.
Exchanging $r_D$ and $r_C$ instead gives a limiting distribution concentrated on a nonempty subset of $A_C$.
The two sets are disjoint, so the limiting distributions differ even for the same initial distribution.
When equivalent decision authority is required, influence symmetry therefore fails.

\myparagraph{Path-robustness.}
If more than one outcome has positive limiting probability, $X_\infty$ contains distinct outcomes $x$ and $y$.
Transfer a sufficiently small probability $\varepsilon>0$ from $y$ to $x$ in $p_0$, keeping all probabilities positive.
This change leaves $p_0(X_\infty)$ unchanged but increases the limiting probability of $x$ by $\varepsilon/p_0(X_\infty)$.
The two initial distributions therefore yield different limiting distributions, violating path-robustness.
\end{proof}

\section{Proofs for Section~\ref{sec:safety}}
\label{app:safety}

The following proof applies the standard safety-preservation argument to the model in Section~\ref{sec:safety}~\cite{ames2019cbf,hsu2024safetyfilter}.

\restated{\rssafe*}

\begin{proof}[Proof of Proposition~\ref{prop:safety-preservation}]
Fix any $\pi\in\Pi$, any $(\mathcal{P}_0,\mathcal{A}_0,\mathcal{E}_0)\in \mathcal{S}_0$, and any sequence $(\mathcal{P}_t,\mathcal{A}_t,\mathcal{E}_t)_{t\ge0}$ permitted by the model under $\pi$ and $\sigma$.
Since $\mathcal{S}_0\subseteq \mathcal{S}$, the initial triple belongs to $\mathcal{S}$.
Suppose $(\mathcal{P}_t,\mathcal{A}_t,\mathcal{E}_t)\in \mathcal{S}$.
The assumption $(\mathcal{P}_t,\mathcal{A}_t,\mathcal{E}_t)\in B_t$ gives $(\mathcal{P}_t,\mathcal{A}_t,\mathcal{E}_t)\in B_t\cap \mathcal{S}$.
Applying~\eqref{eq:safety-preservation} to the actual triple yields
\[
 \mathcal T\bigl(\mathcal{P}_t,\mathcal{A}_t,\mathcal{E}_t,a_t,\sigma(o_t)\bigr)\subseteq \mathcal{S}.
\]
By~\eqref{eq:safety-dynamics}, $(\mathcal{P}_{t+1},\mathcal{A}_{t+1},\mathcal{E}_{t+1})$ belongs to this set and is therefore in $\mathcal{S}$.
Induction gives $(\mathcal{P}_t,\mathcal{A}_t,\mathcal{E}_t)\in \mathcal{S}$ for every $t\ge0$.
The policy, initial state, and sequence were arbitrary, so the conclusion holds throughout the stated model.
\end{proof}

The transition model must include the effects of delaying, blocking, halting, or undoing an action; these interventions are not assumed to preserve safety automatically.
The condition is sufficient, not necessary: a different layer or a smaller state estimate that still contains the actual state may succeed when this condition fails.
The result does not establish task completion or protection from harms omitted from $\mathcal{S}$.

\end{document}